\pdfoutput=1
\documentclass[10pt]{article}

\usepackage{amsmath}
\usepackage{amsthm}

\usepackage[preprint]{tmlr}
\usepackage{amssymb}
\usepackage{graphicx}
\usepackage[hidelinks]{hyperref}
\hypersetup{pdftitle={Statistical Inference for Federated Learning with Compressed Communication and Decayed Error Feedback}, pdfauthor={Alireza Moayedikia}}
\newcommand{\BlackBox}{\rule{1.5ex}{1.5ex}}
\newtheorem{theorem}{Theorem}
\newtheorem{lemma}[theorem]{Lemma}
\newtheorem{proposition}[theorem]{Proposition}
\newtheorem{remark}[theorem]{Remark}
\newtheorem{corollary}[theorem]{Corollary}

\usepackage{mathtools}
\usepackage{bm}
\usepackage{booktabs}
\usepackage{xcolor}
\usepackage{float}
\usepackage{enumitem}

\newtheorem{assumption}[theorem]{Assumption}

\makeatletter
\@addtoreset{theorem}{section}
\makeatother

\makeatletter
\renewenvironment{proof}[1][\proofname]{%
  \par\medskip\noindent{\bfseries #1\@addpunct{.}}\ \ignorespaces
}{%
  \hfill\BlackBox\\[2mm]
}
\makeatother
\providecommand{\proofname}{Proof}
\renewcommand{\proofname}{Proof}

\newcommand{\R}{\mathbb{R}}
\newcommand{\E}{\mathbb{E}}
\renewcommand{\Pr}{\mathbb{P}}
\newcommand{\F}{\mathcal{F}}
\newcommand{\N}{\mathcal{N}}
\newcommand{\Cc}{\mathcal{C}}
\newcommand{\Rr}{\mathcal{R}}
\newcommand{\ind}{\mathbf{1}}
\newcommand{\norm}[1]{\lvert #1\rvert}
\newcommand{\inner}[2]{\langle #1,#2\rangle}
\newcommand{\avg}[1]{\bar{#1}}
\DeclareMathOperator{\Cov}{Cov}
\DeclareMathOperator{\sign}{sign}
\setlist{itemsep=2pt,topsep=4pt}

\begin{document}
\sloppy
\raggedbottom
\setlength{\emergencystretch}{3em}

\title{Statistical Inference for Federated Learning with\\ Compressed Communication and Decayed Error Feedback}

\author{\name Alireza Moayedikia \email amoayedikia@swin.edu.au \\
       \addr Department of Business Technology and Entrepreneurship\\
       School of Business, Law and Entrepreneurship\\
       Swinburne University of Technology\\
       John Street, Hawthorn, VIC 3122, Australia}

\maketitle

\begin{abstract}
Federated learning often compresses the gradients that clients send and stores the discarded part in a local memory, to be added back later. When this memory is decayed, part of the discarded information is lost for good. We study the effect of this loss on confidence intervals built from averaged stochastic gradient descent. The loss shifts the averaged estimate in proportion to the share of memory lost at each step but leaves its limiting variance unchanged. The usual intervals keep their nominal coverage when the decay vanishes faster than the standard error, but with a slower decay their coverage can collapse as more data arrive. We remove the shift with the mean of the gradients computed during training, which plug-in intervals already require. The corrected intervals are asymptotically valid for every contractive compressor, including the biased ones used in practice. For sparsification that keeps the largest entries, we identify the shift exactly through the stationary law of a Markov chain with a discontinuous transition, and show when the usual intervals lose coverage. We verify the required conditions for linear and logistic regression with continuous and binary covariates. Simulations and an analysis of health insurance data agree with the theory.
\end{abstract}

\section{Introduction}
\label{sec:intro}

In federated learning, clients that hold separate data sets fit one model together and share only model updates \citep{mcmahan2017,kairouz2021}. Communication is often the bottleneck, so clients compress what they send. A popular choice is to send only the few largest entries of the update, or a coarse version of it \citep{alistarh2017,alistarh2018,beznosikov2023}. Such compressors are biased, and using them directly can prevent convergence \citep{karimireddy2019,beznosikov2023}. The standard remedy is \emph{error feedback}. Each client stores what the compressor discarded and adds it to the next update \citep{seide2014,stich2018,karimireddy2019}. With error feedback, compression does not affect the leading statistical term in the convergence rate \citep{stich2020}.

Some methods carry forward only a part of the stored error. \citet{wu2018} weight the accumulated error by a time-decaying factor, and the partial error feedback of \citet{redie2026} multiplies the residual by a factor below one and uses the rest only for a local look-ahead step. Decayed feedback is also used outside federated learning. The optimiser of \citet{moayedikia2026bridging} compresses its momentum to low rank and adds the residual back with a decay factor below one. Decay limits the size and the staleness of the memory. It also means that a fraction of the discarded gradient never reaches the model. Earlier work has bounded this leakage as an optimisation error \citep{moayedikia2026buffer}. Its effect on statistical inference has not been studied.

This paper asks when a confidence interval computed from such an algorithm can be trusted. We consider the average of the iterates of stochastic gradient descent \citep{ruppert1988,polyak1992}, which is the usual basis for inference \citep{chen2020,lee2022,li2022}. Let $\gamma=1-\lambda$ be the factor applied to the memory at each step, and let $T$ be the number of steps. Our main results are as follows.

\begin{enumerate}
\item \textbf{An expansion for every contractive compressor} (Theorem~\ref{thm:expansion}). The centred average equals the usual Gaussian term plus $\lambda H^{-1}\avg u_T$, up to smaller terms. Here $H$ is the Hessian at the optimum and $\avg u_T$ is an average of the stored memories divided by the step size. The variance is the same as with no compression.
\item \textbf{Corrected intervals at no extra cost} (Corollary~\ref{cor:corrected} and Proposition~\ref{prop:cov}). The mean of the gradients computed during the run estimates $\lambda\avg u_T$, so the shift can be removed. The correction has the form of the one-step estimator that \citet{gu2024} use for uncompressed decentralised training. We prove that it cancels the effect of lost memory, and that the corrected intervals are asymptotically valid for every contractive compressor under a mild condition on $\lambda$. Clients store and send nothing beyond what plug-in intervals already need.
\item \textbf{A sharp threshold} (Theorem~\ref{thm:shift} and Corollary~\ref{cor:threshold}). For top-$k$ sparsification, $\avg u_T$ converges to a constant vector $m$, the mean of the stationary law of a Markov chain. The usual intervals are valid when $\lambda\ll T^{-1/2}$. They are off-centre by an explicit amount when $\lambda$ is of order $T^{-1/2}$. When $\lambda\gg T^{-1/2}$ their coverage tends to zero for every coefficient with $(H^{-1}m)_i\neq0$.
\item \textbf{Verified conditions} (Theorem~\ref{thm:models}). The chain has a discontinuous transition, because top-$k$ is discontinuous, and ties between entries have positive probability when covariates are binary. We give conditions under which the limit exists and prove them for linear and logistic regression, for every $k$ and for designs that mix an intercept, binary covariates and continuous covariates.
\end{enumerate}

The threshold has a practical consequence. The standard error shrinks as the run gets longer. If the decay shrinks more slowly than the standard error, a non-zero shift comes to dominate, and the usual intervals become \emph{less} reliable as more data are used. In our simulations with ten per cent of the memory lost at each step, the coverage of a nominal 95\% interval fell as low as 0.02, and in the health insurance data it fell to zero for some coefficients. The corrected intervals stayed close to 95\%.

Section~\ref{sec:related} reviews related work. Section~\ref{sec:setting} gives the algorithm and the assumptions, and Section~\ref{sec:results} the main results. Section~\ref{sec:procedure} describes how the intervals are computed. Sections~\ref{sec:simulation} and~\ref{sec:rand} contain the simulations and the data analysis, and Section~\ref{sec:discussion} discusses limitations. All proofs are in the appendices.

\section{Related work}
\label{sec:related}

\paragraph{Inference with stochastic gradient descent.} \citet{ruppert1988} and \citet{polyak1992} showed that the averaged iterate is asymptotically normal with the optimal covariance. \citet{chen2020} gave plug-in and batch-means estimators of that covariance, and \citet{zhu2023} an online batch-means estimator. \citet{fang2018} proposed a bootstrap, and \citet{lee2022} intervals based on random scaling that need no covariance estimate. All of these methods centre the interval at the average itself, so none of them can detect or remove a shift of the centre.

\paragraph{Inference in federated learning.} \citet{li2022} proved a functional central limit theorem for local stochastic gradient descent and derived plug-in and random-scaling intervals. \citet{gu2024} proved asymptotic normality for decentralised local stochastic gradient descent with a growing number of clients, both for the average and for a one-step estimator that uses the gradients of the run. \citet{bonnerjee2026} and \citet{levin2026} obtained Gaussian approximation rates, the latter for linear stochastic approximation together with a multiplier bootstrap. \citet{xia2025} and \citet{chen2026} developed inference under differential privacy, for one data set and for a model passed between clients by a random walk. The last paper also accounts for the sampling error of finite local data sets. None of these papers treats biased compression with error feedback.

The closest result is due to \citet{philippenko2024}. They proved a central limit theorem for compressed distributed least squares, including a version with a memory term for clients with different optima. Their compressors are unbiased and their memory tracks the client gradients. With unbiased compression the centre of the limit is correct and the \emph{covariance} changes. With biased compression and decayed error feedback the opposite happens. The covariance is that of the uncompressed method, and the \emph{centre} moves.

\paragraph{Error feedback.} Error feedback was introduced as a heuristic by \citet{seide2014} and analysed by \citet{stich2018}, \citet{alistarh2018}, \citet{karimireddy2019} and \citet{stich2020}. \citet{li2023} studied it in federated non-convex problems, \citet{richtarik2021} proposed a variant that compresses gradient differences, and \citet{bergthomsen2026} gave tight rates. These papers bound optimisation error and do not give limit distributions. Several variants change how much of the memory is reinjected. The methods of \citet{wu2018}, \citet{redie2026} and \citet{moayedikia2026bridging} discount the stored error. In contrast, the partial error feedback of \citet{abdi2020}, as described by \citet{liconef2023}, adds back only a part of the stored error at each step but keeps the rest in memory, so nothing is lost. Our results concern memory that is lost.

\paragraph{Shifted limits and Markov noise.} A bias that does not vanish on the scale of the standard error is well known for constant step sizes. \citet{dieuleveut2020} expanded it in the step size and removed it by Richardson--Romberg extrapolation, \citet{mangold2025} did the same for federated averaging, and \citet{versini2026} expanded the bias of decentralised methods. \citet{lauand2024} studied the bias of averaged stochastic approximation under Markov noise. In our problem the step sizes decrease and the shift comes from the lost memory, so it can be estimated from the memories or the gradients of a single run. The general theory of \citet{fort2015} covers stochastic approximation driven by a Markov chain that depends on the parameter. Its result for averages requires the scaled remainder to vanish, which excludes a shift, and the regularity that it asks of controlled chains is hard to check for a discontinuous compressor. \citet{limarkov2023} treated inference with Markovian data. Our proof that the memory settles to a stationary law uses a coupling argument in the spirit of \citet{diaconis1999} and \citet{hairer2011}.

\section{Setting}
\label{sec:setting}

\subsection{Algorithm}

There are $M$ clients. At step $t$, client $j$ draws $\xi_t^j$, independently over $t$ and $j$ and with a law that may depend on $j$, and computes a stochastic gradient. The goal is to estimate the minimiser $x^*\in\R^d$ of the average population loss. It is convenient to write everything relative to $x^*$. Let $g^j(\theta,\xi)$ be the gradient of client $j$ at $x^*+\theta$, let $F(\theta)$ be the average population loss at $x^*+\theta$, and put
\[
\nabla F(\theta)=\frac1M\sum_{j=1}^M\E\,g^j(\theta,\xi^j),\quad \nabla F(0)=0,\quad H=\nabla^2F(0),\quad G_t^j=g^j(0,\xi_t^j),\quad \theta_t=x_t-x^* .
\]
A bar denotes an average over clients, for example $\avg G_t=\frac1M\sum_jG_t^j$. Clients may have different optima, so $\E\,G^j$ need not be zero, but $\E\,\avg G=0$.

A \emph{compressor} is a measurable map $\Cc:\R^d\to\R^d$. Its residual is $\Rr(v)=v-\Cc(v)$. We say that $\Cc$ is $\delta$-contractive, with $\delta\in(0,1]$, if
\begin{equation}
\label{eq:contractive}
\norm{\Rr(v)}^2\le(1-\delta)\norm{v}^2\qquad\text{for all }v\in\R^d ,
\end{equation}
where $\norm{\cdot}$ is the Euclidean norm. The leading example is top-$k$, which keeps the $k$ entries that are largest in absolute value, with ties given to the lowest index. It is $\delta$-contractive with $\delta=k/d$ \citep{stich2018}.

Let $\eta_t=\eta_0(t+t_0)^{-\alpha}$ with $\eta_0>0$ and a fixed $t_0\ge0$, let $\gamma=1-\lambda$ with $\lambda=\lambda_T\in[0,1]$, and let $e_0^j=0$. For $t=1,\dots,T$,
\begin{equation}
\label{eq:algorithm}
b_t^j=\eta_t\,g^j(\theta_t,\xi_t^j)+\gamma\,e_{t-1}^j,\qquad e_t^j=\Rr(b_t^j),\qquad x_{t+1}=x_t-\frac1M\sum_{j=1}^M\bigl(b_t^j-e_t^j\bigr).
\end{equation}
Client $j$ sends $\Cc(b_t^j)=b_t^j-e_t^j$ and keeps $e_t^j$. The choice $\gamma=1$ is full error feedback, and $\gamma=0$ is compression with no memory. The start $x_1$ is fixed.

The first $T_0=\lfloor\rho T\rfloor$ steps are discarded as a warm-up, for a fixed $\rho\in[0,1)$. Let $n=T-T_0$. The estimator and the average scaled memory are
\begin{equation}
\label{eq:averages}
\avg x_T=\frac1n\sum_{t=T_0+1}^Tx_t,\qquad \avg u_T=\frac1n\sum_{t=T_0+1}^T\frac{\avg e_{t-1}}{\eta_t}.
\end{equation}

\subsection{Assumptions}

$K$ denotes a finite constant that may change from line to line and does not depend on $t$, $T$ or $\lambda$.

\begin{assumption}[Loss and gradients]
\label{ass:loss}
\textup{(a)} $H$ is positive definite and $\norm{\nabla F(\theta)-H\theta}\le K\norm\theta^2$ for all $\theta$. \textup{(b)} For each $j$, $\E\norm{G^j}^2<\infty$ and $\E\norm{g^j(\theta,\xi^j)-G^j}^2\le K\norm\theta^2$ for all $\theta$.
\end{assumption}

\begin{assumption}[Growth]
\label{ass:growth}
One of the following holds for some $\mu>0$.
\begin{enumerate}[label=\textup{(\alph*)}]
\item $\inner{\theta}{\nabla F(\theta)}\ge\mu\norm\theta^2$ for all $\theta$.
\item $\inner{\theta}{\nabla F(\theta)}\ge\mu\min(\norm\theta^2,\norm\theta)$ for all $\theta$, and $\norm{g^j(\theta,\xi^j)}\le K$ almost surely for all $\theta$ and $j$.
\end{enumerate}
\end{assumption}

\begin{assumption}[Step sizes]
\label{ass:steps}
$1/2<\alpha<1$. If $\nabla F$ is linear, $0<\alpha<1$ is enough.
\end{assumption}

Assumption~\ref{ass:growth}(a) covers linear regression and ridge-penalised logistic regression. Part (b) covers logistic regression with bounded covariates. There $F$ is convex with $H\succ0$, so $\inner{\theta/\norm\theta}{\nabla F(\theta)}$ is non-decreasing along rays and is bounded below by a multiple of $\min(\norm\theta,1)$. For linear regression with $g^j(\theta,\xi)=a(a^\top\theta-r)$, where $a$ is the covariate vector and $r$ the error at $x^*$, Assumption~\ref{ass:loss} holds when $\E\norm a^4<\infty$ and $\E\norm a^2r^2<\infty$.

These assumptions suffice for the expansion and for the corrected intervals. To identify the shift we need two more conditions. They concern the \emph{frozen chain} of a client,
\begin{equation}
\label{eq:frozen}
v_t=\Rr(G_t+v_{t-1}),\qquad G_1,G_2,\dots\text{ independent copies of }G^j .
\end{equation}
This is the recursion for the memory in units of the step size, with the parameter fixed at $x^*$ and no decay.

\begin{assumption}[Merging]
\label{ass:merge}
For every $\varrho>0$ there are $N\ge1$ and $p>0$ such that two frozen chains started from any two points of $\{\norm v\le\varrho\}$ and driven by the same $G_1,G_2,\dots$ are equal after $N$ steps with probability at least $p$.
\end{assumption}

\begin{assumption}[No accidental ties]
\label{ass:ties}
For each client one of the following holds.
\begin{enumerate}[label=\textup{(\roman*)}]
\item For all $i\ne l$, neither $G_i-G_l$ nor $G_i+G_l$ has an atom.
\item $g(\theta,\xi)=s(\theta,\xi)\,a$ with $a$ the covariate vector, and given $a$ the law of $s(0,\xi)$ has no atom.
\item $g(\theta,\xi)=s(\theta,\xi)\,a$. Given the discrete covariates $D$ (including the intercept), the law of $s(0,\xi)$ has no atom, and for every continuous covariate $i$ and every $l\ne i$ the law of $s(0,\xi)(a_i\pm a_l)$ has no atom.
\end{enumerate}
\end{assumption}

Assumption~\ref{ass:merge} says that the chain forgets its start. Assumption~\ref{ass:ties} rules out ties that a small change of the parameter could break in either direction. Parts (ii) and (iii) allow the structural ties that occur, for example, between an intercept and a binary covariate equal to one.

\section{Main results}
\label{sec:results}

Let $S=\Cov(\avg G_t)=M^{-2}\sum_j\Cov(G^j)$ and $V=H^{-1}SH^{-1}$. This is the limiting covariance of averaged stochastic gradient descent with no compression.

\subsection{Expansion and corrected intervals for every contractive compressor}

\begin{theorem}[Expansion]
\label{thm:expansion}
Let $\Cc$ be $\delta$-contractive, let Assumptions~\ref{ass:loss}--\ref{ass:steps} hold and let $\lambda_T\to0$. Then $\avg u_T=O_p(1)$ and
\[
\sqrt n\,(\avg x_T-x^*)=Z_T+\sqrt n\,\lambda_T\,H^{-1}\avg u_T+o_p\bigl(1+\sqrt n\,\lambda_T\bigr),\qquad Z_T\Rightarrow\N(0,V).
\]
In particular, if $\sqrt T\lambda_T\to0$ then $\sqrt n(\avg x_T-x^*)\Rightarrow\N(0,V)$.
\end{theorem}

The theorem has three messages. Compression does not change the variance. Full error feedback, or a decay that vanishes faster than $T^{-1/2}$, leaves the usual inference intact. For $\lambda=0$ this is what the analysis of perturbed iterates by \citet{li2022} suggests, and we do not regard it as the main contribution. Finally, the first-order effect of decay is an explicit function of memories that the clients have stored.

The memories need not be recorded to estimate the shift. Let
\[
\widehat g_T=\frac1n\sum_{t=T_0+1}^T\avg g_t,\qquad \avg g_t=\frac1M\sum_{j=1}^Mg^j(\theta_t,\xi_t^j),
\]
be the mean of the uncompressed gradients computed during the run. With $y_t=\theta_t-\avg e_{t-1}$, the algorithm \eqref{eq:algorithm} gives the exact identity
\[
\widehat g_T=\lambda_T\avg u_T+\frac1n\sum_{t=T_0+1}^T\frac{y_t-y_{t+1}}{\eta_t},
\]
and the last term is of smaller order than $T^{-1/2}+\lambda_T$. Thus $\widehat g_T$ estimates $\lambda_T\avg u_T$, and $\widehat H^{-1}\widehat g_T$ estimates the shift. The following correction has the form of the one-step estimator of \citet{gu2024}, who subtract the same quantity in uncompressed decentralised training with step sizes of order $1/t$, to allow more clients. Here its role is to cancel the effect of lost memory.

\begin{corollary}[Corrected estimator]
\label{cor:corrected}
Let the conditions of Theorem~\ref{thm:expansion} hold, let $\widehat H$ satisfy $\widehat H-H=O_p(T^{-1/2}+T^{-\alpha/2}+\lambda_T)$ and put
\begin{equation}
\label{eq:corrected}
\widehat x_T=\avg x_T-\widehat H^{-1}\widehat g_T .
\end{equation}
If $\lambda_T=o(T^{-1/4})$ and $\lambda_T=o(T^{-(1-\alpha)/2})$, then $\sqrt n(\widehat x_T-x^*)\Rightarrow\N(0,V)$. The second condition follows from the first when $\alpha\ge1/2$. If $\nabla F$ is linear and $\widehat H-H=O_p(T^{-1/2})$, then $\lambda_T\to0$ is enough.
\end{corollary}

The corollary extends the admissible decay from $o(T^{-1/2})$ to $o(T^{-1/4})$ for every $\alpha\ge1/2$. For linear gradients and $\widehat H$ as in Proposition~\ref{prop:cov}, any vanishing decay is allowed. The corollary uses neither Assumption~\ref{ass:merge} nor Assumption~\ref{ass:ties}, and the compressor may be any contractive map. The rate $T^{-1/4}$ comes from the curvature of the loss, and the second condition from the error of $\widehat H$.

For feasible intervals, let $h^j(\theta,\xi)$ be the Hessian of the loss of client $j$ at $x^*+\theta$ and define
\begin{align}
\label{eq:plugin}
\widehat H&=\frac1{nM}\sum_{t=T_0+1}^T\sum_{j=1}^Mh^j(\theta_t,\xi_t^j), &
\widehat S&=\frac1{M^2}\sum_{j=1}^M\Bigl(\frac1n\sum_{t=T_0+1}^Tg_t^jg_t^{j\top}-\avg g^{\,j}\avg g^{\,j\top}\Bigr),
\end{align}
where $g_t^j=g^j(\theta_t,\xi_t^j)$ and $\avg g^{\,j}=\frac1n\sum_{t>T_0}g_t^j$. Both use only quantities computed during the run, and $\widehat g_T=\frac1M\sum_j\avg g^{\,j}$ is a by-product of $\widehat S$.

\begin{proposition}[Covariance estimation]
\label{prop:cov}
Let the conditions of Theorem~\ref{thm:expansion} hold. Suppose that $\nabla^2F(\theta)=\frac1M\sum_j\E\,h^j(\theta,\xi^j)$, $\lVert\nabla^2F(\theta)-H\rVert\le K\norm\theta$ and $\E\lVert h^j(\theta,\xi^j)\rVert^2\le K$ for all $\theta$ and $j$. Then $\widehat H-H=O_p(T^{-1/2}+T^{-\alpha/2}+\lambda_T)$ and $\widehat S\to S$ in probability. If $\nabla F$ is linear, $\widehat H-H=O_p(T^{-1/2})$. Consequently, if $V_{ii}>0$ and $\lambda_T$ satisfies the conditions of Corollary~\ref{cor:corrected}, which for linear $\nabla F$ reduce to $\lambda_T\to0$, the interval
\begin{equation}
\label{eq:interval}
(\widehat x_T)_i\pm z_{1-\beta/2}\sqrt{(\widehat H^{-1}\widehat S\widehat H^{-1})_{ii}/n}
\end{equation}
covers $x^*_i$ with probability tending to $1-\beta$.
\end{proposition}

\subsection{The size of the shift and the threshold}

\begin{theorem}[Exact shift]
\label{thm:shift}
Let $\Cc$ be top-$k$, let Assumptions~\ref{ass:loss}--\ref{ass:ties} hold and let $\lambda_T\to0$. Then for each client the frozen chain \eqref{eq:frozen} has a unique stationary law, with finite second moment and mean $m_j$. With $m=\frac1M\sum_jm_j$, we have $\avg u_T\to m$ in probability and
\[
\sqrt n\,(\avg x_T-x^*)=Z_T+\sqrt n\,\lambda_T\,H^{-1}m+o_p\bigl(1+\sqrt n\,\lambda_T\bigr),\qquad Z_T\Rightarrow\N(0,V).
\]
\end{theorem}

\begin{corollary}[Threshold]
\label{cor:threshold}
Under the conditions of Theorem~\ref{thm:shift}, consider the usual interval, which is \eqref{eq:interval} centred at $\avg x_T$, with a consistent covariance estimator and $V_{ii}>0$.
\begin{enumerate}[label=\textup{(\roman*)}]
\item If $\sqrt n\,\lambda_T\to0$, its coverage tends to $1-\beta$.
\item If $\sqrt n\,\lambda_T\to c\in(0,\infty)$, then $\sqrt n(\avg x_T-x^*)\Rightarrow\N(cH^{-1}m,V)$, and its coverage is below $1-\beta$ in the limit whenever $(H^{-1}m)_i\ne0$.
\item If $\sqrt n\,\lambda_T\to\infty$ and $(H^{-1}m)_i\ne0$, its coverage tends to $0$.
\end{enumerate}
\end{corollary}

\begin{corollary}[Symmetry]
\label{cor:symmetry}
If each $G^j$ is symmetric about zero, then $m=0$.
\end{corollary}

Symmetry holds, for example, in linear regression with symmetric errors when all clients share the same $x^*$. It fails in general when clients have different optima, because then $\E\,G^j\ne0$, and in logistic regression, because the gradient noise is skewed. Client heterogeneity is therefore one source of the shift, but not the only one.

\subsection{Models for which the conditions hold}

A covariate is called binary if it takes the values 0 and 1. For logistic regression, $Y\in\{0,1\}$ and $g(\theta,\xi)=\{\sigma(a^\top(x^*+\theta))-Y\}a$ with $\sigma(z)=1/(1+e^{-z})$. We assume that covariates are bounded and that $0<\Pr(Y=1\mid a)<1$. In some cases we multiply each client gradient by an independent \emph{random multiplier} $\omega$, uniform on $[1-\kappa,1+\kappa]$ with a small $\kappa\in(0,1)$. The gradient stays unbiased and its second moment grows by the factor $1+\kappa^2/3$, which is about $0.3\%$ for $\kappa=0.1$.

\begin{theorem}[Verified models]
\label{thm:models}
Assumptions~\ref{ass:merge} and~\ref{ass:ties} hold for top-$k$ in the following cases, under the design conditions for merging in Lemmas~\ref{lem:linear}, \ref{lem:logistic1} and~\ref{lem:allk} and, for logistic regression, the conditions that exclude ties in Lemma~\ref{lem:logisticties}.
\begin{enumerate}[label=\textup{(\alph*)}]
\item Linear regression whose error at $x^*$ has, given the covariates, a density that is positive on the whole line. The design may contain an intercept, binary covariates and continuous covariates in any combination, and $1\le k<d$.
\item Logistic regression with an intercept and at least one continuous covariate that has a non-zero coefficient, for $1\le k<d$, where the continuous covariates have a joint density given the binary covariates. For $k=1$ with binary covariates, the random multiplier is used, and the joint density is then not needed.
\item Logistic regression with an intercept in which all other covariates are binary, or in which all continuous covariates have zero coefficients, for $1\le k<d$, with the random multiplier.
\end{enumerate}
\end{theorem}

\begin{remark}[Why a multiplier can be needed]
\label{rem:multiplier}
With only discrete covariates, stored values in logistic regression can cancel exactly. A tie then has positive probability, and an arbitrarily small change of the parameter decides which entry is sent. In a small example with one binary covariate, moving the fitted probability from 0.498 to 0.502 moved the corresponding entry of $m$ from $0.124$ to $-0.011$. With the multiplier it moved only from $0.060$ to $0.053$. The multiplier is relevant only for the exact shift in Theorem~\ref{thm:shift}. The corrected intervals do not need it.
\end{remark}

\begin{remark}[Data sets that are resampled]
\label{rem:resampling}
If the rows of a finite data set are drawn with replacement, the covariates have no density and Theorem~\ref{thm:models} does not apply. Theorem~\ref{thm:expansion}, Corollary~\ref{cor:corrected} and Proposition~\ref{prop:cov} still apply, and the target is then the fit to the full data set. Inference about a wider population must add the sampling error of the data set itself, as in \citet{chen2026}.
\end{remark}

\section{Computing the intervals}
\label{sec:procedure}

The procedure needs no change to the training loop beyond what plug-in intervals already require \citep{chen2020,li2022}.
\begin{enumerate}
\item During the window $t>T_0$, each client accumulates its Hessians, gradients and gradient outer products as in \eqref{eq:plugin}. If this is too costly, a subsample of the steps is enough for the Hessians and the outer products. The gradients are summed over every step, because their mean must be accurate to smaller order than the standard error.
\item At the end, each client sends its running sums once. The server forms $\widehat g_T$, $\widehat H$ and $\widehat S$.
\item The server reports $\widehat x_T=\avg x_T-\widehat H^{-1}\widehat g_T$ with the interval \eqref{eq:interval}.
\end{enumerate}

The estimated shift in units of the standard error, $\sqrt n(\widehat H^{-1}\widehat g_T)_i/(\widehat V_{ii})^{1/2}$ with $\widehat V=\widehat H^{-1}\widehat S\widehat H^{-1}$, is also a useful diagnostic. A value well below one means that the usual interval would have been adequate.

The shift can also be estimated from the memories directly. This needs one more running sum per client, of $e_{t-1}^j/\eta_t$, and gives
\[
\widetilde x_T=\avg x_T-\lambda_T\widehat H^{-1}\avg u_T .
\]

\begin{proposition}[Correction by the memory]
\label{prop:memory}
Let the conditions of Theorem~\ref{thm:expansion} hold and let $\widehat H-H=O_p(T^{-1/2}+T^{-\alpha/2}+\lambda_T)$.
\begin{enumerate}[label=\textup{(\alph*)}]
\item $\sqrt n\,(\widetilde x_T-\widehat x_T)=O_p\bigl(T^{(\alpha-1)/2}+\lambda_TT^{\alpha-1/2}\bigr)$. In particular, the two corrections are asymptotically equivalent if $\lambda_T=o(T^{1/2-\alpha})$.
\item If the conditions of Corollary~\ref{cor:corrected} on $\lambda_T$ and $\widehat H$ hold and $\lambda_T=o(T^{1/2-\alpha})$, then $\sqrt n(\widetilde x_T-x^*)\Rightarrow\N(0,V)$.
\end{enumerate}
\end{proposition}

The proof is in Appendix~\ref{app:expansion}. The memory form shows directly where the shift comes from, and for top-$k$ its correction term has the exact limit in Theorem~\ref{thm:shift}. We recommend $\widehat x_T$ in practice, because it needs no additional quantity and one condition fewer.

A one-step update in the classical sense \citep{vandervaart1998} subtracts $\widehat H^{-1}$ times the average uncompressed gradient at $\avg x_T$ itself. It needs a further pass in which each client evaluates and sends such an average, and hence stored or fresh data. We include it as a benchmark and call it the \emph{second-pass update}, to distinguish it from $\widehat x_T$.

\section{Simulations}
\label{sec:simulation}

\subsection{Design}

In the base case there are $d=10$ coefficients: an intercept, four binary covariates with success probability $0.3$, and five standard normal covariates with autoregressive correlation $0.3$, truncated at $\pm3$. There are $M=4$ clients with different coefficients, top-$2$ compression and $T=50{,}000$ steps, of which the first 20\% are discarded. Client coefficients are a common vector with entries uniform on $[-0.8,0.8]$ plus centred normal deviations with standard deviation $0.8$ before centring. Linear regression has standard normal errors. The step size is $\eta_0(t+t_0)^{-0.6}$ with $\eta_0=1.5$ for linear and $\eta_0=6$ for logistic regression, and $t_0$ is set from $d$ and $\eta_0$ so that early steps are stable. Logistic runs use the random multiplier with $\kappa=0.1$. One factor is changed at a time, which gives 12 settings for each model.

We compare the usual interval, the corrected interval \eqref{eq:interval} and the interval centred at the second-pass update, for $\gamma\in\{1,0.98,0.95,0.9,0.8\}$. We also run the method with no compression and with unbiased random sparsification that sends the same number of entries. All methods in a repetition see the same data, and everything in the intervals is estimated from the run. Each setting has 1,000 repetitions, so a coverage of $0.95$ has a simulation standard error of about $0.007$. We report the coefficient with the \emph{lowest} coverage. As the minimum of $d$ noisy proportions, it is expected to fall slightly below $0.95$ even for exact intervals. The code uses Numba \citep{lam2015}.

\subsection{Results}

Table~\ref{tab:sim} gives the lowest coverage in every setting. Four points stand out.

\begin{table}[H]
\centering\small
\caption{Coverage of nominal 95\% intervals for the coefficient with the lowest coverage, over 1,000 repetitions. The base case has 10 coefficients, top-2 compression, 4 clients and $T=50{,}000$. Each other row changes one factor.}
\label{tab:sim}
\vskip 6pt
\begin{tabular}{lcccccc}
\toprule
 & No com- & \multicolumn{3}{c}{Usual interval} & Corrected & Second pass \\ \cmidrule(lr){3-5}
Setting & pression & $\gamma=1$ & $\gamma=0.95$ & $\gamma=0.9$ & $\gamma=0.9$ & $\gamma=0.9$ \\ \midrule
\multicolumn{7}{l}{\emph{Linear regression}} \\
Base case & 0.935 & 0.936 & 0.938 & 0.931 & 0.940 & 0.940 \\
Identical clients & 0.938 & 0.938 & 0.935 & 0.933 & 0.939 & 0.944 \\
Half the client differences & 0.946 & 0.946 & 0.945 & 0.946 & 0.946 & 0.947 \\
Send 1 of 10 & 0.941 & 0.941 & 0.874 & 0.701 & 0.945 & 0.944 \\
Send 5 of 10 & 0.936 & 0.936 & 0.937 & 0.935 & 0.935 & 0.938 \\
5 coefficients, send 1 & 0.947 & 0.947 & 0.803 & 0.439 & 0.943 & 0.946 \\
20 coefficients, send 4 & 0.934 & 0.933 & 0.922 & 0.838 & 0.932 & 0.929 \\
2 clients & 0.944 & 0.944 & 0.942 & 0.941 & 0.943 & 0.944 \\
10 clients & 0.943 & 0.943 & 0.936 & 0.817 & 0.938 & 0.936 \\
$T=10{,}000$ & 0.944 & 0.944 & 0.942 & 0.941 & 0.941 & 0.944 \\
$T=20{,}000$ & 0.938 & 0.937 & 0.940 & 0.938 & 0.936 & 0.933 \\
$T=100{,}000$ & 0.943 & 0.943 & 0.941 & 0.936 & 0.941 & 0.942 \\
\midrule
\multicolumn{7}{l}{\emph{Logistic regression}} \\
Base case & 0.941 & 0.942 & 0.830 & 0.583 & 0.940 & 0.936 \\
Identical clients & 0.931 & 0.931 & 0.790 & 0.418 & 0.935 & 0.947 \\
Half the client differences & 0.933 & 0.933 & 0.762 & 0.411 & 0.935 & 0.944 \\
Send 1 of 10 & 0.930 & 0.930 & 0.767 & 0.322 & 0.931 & 0.933 \\
Send 5 of 10 & 0.930 & 0.930 & 0.932 & 0.933 & 0.934 & 0.936 \\
5 coefficients, send 1 & 0.941 & 0.941 & 0.583 & 0.120 & 0.937 & 0.937 \\
20 coefficients, send 4 & 0.928 & 0.928 & 0.405 & 0.022 & 0.928 & 0.927 \\
2 clients & 0.930 & 0.929 & 0.850 & 0.553 & 0.928 & 0.936 \\
10 clients & 0.946 & 0.946 & 0.746 & 0.321 & 0.941 & 0.941 \\
$T=10{,}000$ & 0.934 & 0.935 & 0.918 & 0.862 & 0.933 & 0.938 \\
$T=20{,}000$ & 0.941 & 0.942 & 0.907 & 0.790 & 0.940 & 0.940 \\
$T=100{,}000$ & 0.939 & 0.939 & 0.700 & 0.331 & 0.939 & 0.948 \\
\bottomrule
\end{tabular}
\end{table}

\emph{Decay breaks the usual intervals.} With $\gamma=0.9$ the lowest coverage in logistic regression is 0.58 in the base case, and 0.02 with 20 coefficients. In linear regression the base case is almost unaffected, but coverage falls to 0.44 with five coefficients and top-$1$. The harm is negligible when half of the entries are sent.

\emph{The problem grows with the length of the run.} In the logistic base case with $\gamma=0.9$, the largest bias rises from 0.81 to 1.11, 1.76 and 2.49 standard errors as $T$ goes from 10,000 to 20,000, 50,000 and 100,000, while $\lambda$ stays at 0.1. Corollary~\ref{cor:threshold} assumes $\lambda_T\to0$ and does not cover a fixed $\lambda$, but the trend is the one it describes when $\sqrt n\,\lambda_T$ grows.

\emph{Identical clients are not safe.} When clients are identical, the shift disappears in linear regression with symmetric errors, in line with Corollary~\ref{cor:symmetry}. It remains in logistic regression.

\emph{The correction restores coverage.} Over all settings and decay levels, the coverage of the corrected intervals averaged over coefficients lies between 0.943 and 0.955, and the lowest value for a single coefficient is 0.926. The second-pass update performs similarly, with a lowest value of 0.927. The memory correction $\widetilde x_T$ of Section~\ref{sec:procedure} has similar coverage at all these fixed levels of decay, with a lowest value of 0.929. Proposition~\ref{prop:memory}(a) proves that the two corrections are equivalent when $\lambda_T=o(T^{1/2-\alpha})$.

Error feedback also keeps the intervals short. The top-$k$ intervals are as wide as those with no compression, to within 0.4\%. Unbiased random sparsification at the same budget has nearly correct coverage, but its intervals are 1.7 to 4.4 times as wide. This is the contrast with \citet{philippenko2024} described in Section~\ref{sec:related}.

\begin{figure}[H]
\centering
\includegraphics[width=\textwidth]{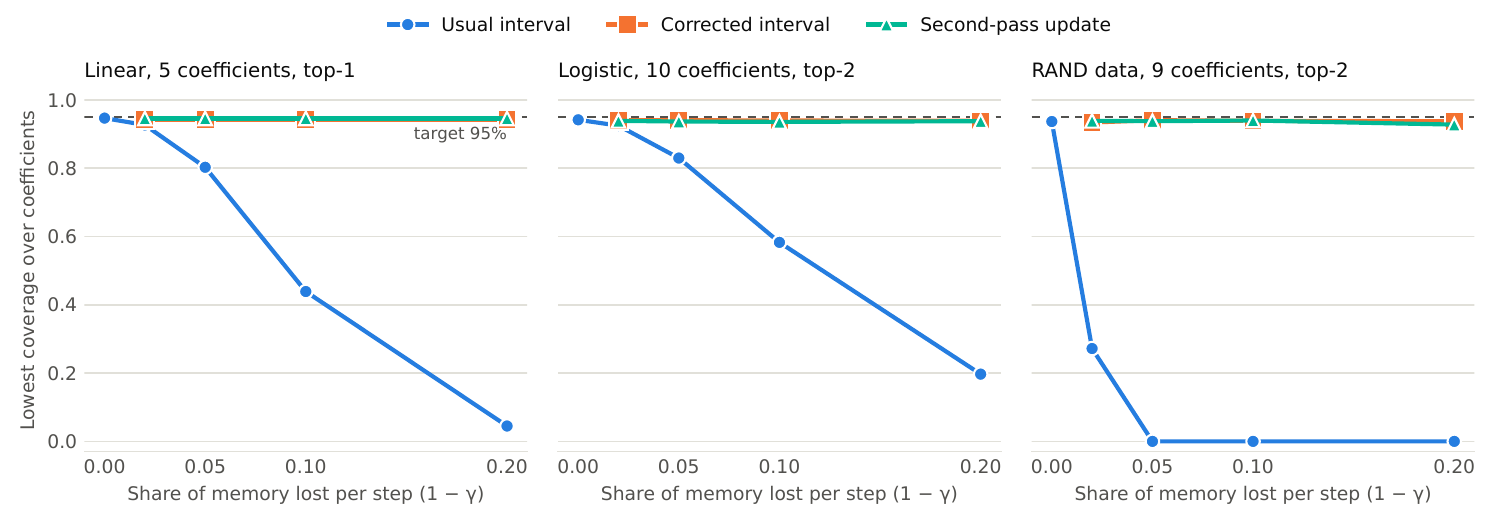}
\caption{Coverage of the nominal 95\% interval for the coefficient with the lowest coverage, against the share of memory lost at each step. Left and centre: simulated data. Right: RAND Health Insurance Experiment with $T=50{,}000$.}
\label{fig:coverage}
\end{figure}

Corollary~\ref{cor:corrected} does not depend on top-$k$. Table~\ref{tab:comp} repeats the base case with two other compressors. The scaled sign $\Cc(v)=(\sum_i\lvert v_i\rvert/d)\sign(v)$ is contractive with $\delta=1/d$ \citep{karimireddy2019}. The second compressor keeps the two largest entries and rounds each towards zero to a power of two, which is contractive with $\delta=3k/(4d)$. It is not positively homogeneous, so Theorem~\ref{thm:shift} would not apply to it even in principle. The corrected intervals have close to nominal coverage in both cases, while the usual intervals do not. Figure~\ref{fig:coverage} summarises the effect of the decay.

\begin{table}[H]
\centering\small
\caption{Lowest coverage of nominal 95\% intervals in the base case with two compressors other than top-$k$, over 1,000 repetitions.}
\label{tab:comp}
\vskip 6pt
\begin{tabular}{llccccc}
\toprule
 & & \multicolumn{3}{c}{Usual interval} & Corrected & Second pass \\ \cmidrule(lr){3-5}
Compressor & Model & $\gamma=1$ & $\gamma=0.95$ & $\gamma=0.9$ & $\gamma=0.9$ & $\gamma=0.9$ \\ \midrule
Scaled sign & Linear & 0.938 & 0.903 & 0.809 & 0.932 & 0.933 \\
Scaled sign & Logistic & 0.929 & 0.843 & 0.668 & 0.935 & 0.941 \\
Top-2, powers of two & Linear & 0.938 & 0.918 & 0.858 & 0.931 & 0.932 \\
Top-2, powers of two & Logistic & 0.928 & 0.820 & 0.454 & 0.936 & 0.939 \\
\bottomrule
\end{tabular}
\end{table}

\section{Health insurance data}
\label{sec:rand}

The RAND Health Insurance Experiment assigned families to insurance plans that differed in cost sharing \citep{manning1987}. We use the 20,190 person-years analysed by \citet{cameron2005}, as distributed with the statsmodels package \citep{seabold2010}. The outcome is whether the person visited a doctor in the year. The nine coefficients are an intercept, binary indicators for an individual deductible plan, a physical limitation, good health, and fair or poor health, and four standardised variables: log coinsurance, log participation incentive, log maximum expenditure and the number of chronic diseases (truncated at three standard deviations).

The purpose is to test the intervals on real covariates and not to draw new conclusions about health care. The data set is treated as the population, so the target is known. It is the logistic regression fit to all rows. Four clients of equal size hold the rows sorted by the number of chronic diseases (two rows are dropped to make the sizes equal), which makes the clients very different. At each step a client draws one of its rows with replacement and sends the two largest entries. By Remark~\ref{rem:resampling}, the corrected intervals are covered by our theory here, while the exact form of the shift is not.

Table~\ref{tab:rand} and the right panel of Figure~\ref{fig:coverage} show the results.

\begin{table}[H]
\centering\small
\caption{Health insurance data: lowest coverage of nominal 95\% intervals over the nine coefficients, over 1,000 repetitions. Without decay there is nothing to correct.}
\label{tab:rand}
\vskip 6pt
\begin{tabular}{lcccccc}
\toprule
 & \multicolumn{3}{c}{$T=50{,}000$} & \multicolumn{3}{c}{$T=200{,}000$} \\ \cmidrule(lr){2-4}\cmidrule(lr){5-7}
Method & Usual & Corrected & Second pass & Usual & Corrected & Second pass \\ \midrule
No compression & 0.937 & -- & -- & 0.938 & -- & -- \\
Top-2, $\gamma=1$ & 0.937 & -- & -- & 0.938 & -- & -- \\
Top-2, $\gamma=0.98$ & 0.272 & 0.934 & 0.939 & 0.002 & 0.940 & 0.941 \\
Top-2, $\gamma=0.95$ & 0.000 & 0.941 & 0.938 & 0.000 & 0.939 & 0.940 \\
Top-2, $\gamma=0.9$ & 0.000 & 0.939 & 0.940 & 0.000 & 0.941 & 0.939 \\
Top-2, $\gamma=0.8$ & 0.000 & 0.938 & 0.928 & 0.000 & 0.844 & 0.785 \\
\bottomrule
\end{tabular}
\end{table}

Losing 2\% of the memory at each step is already enough to reduce the lowest coverage to 0.27 at $T=50{,}000$ and to almost zero at $T=200{,}000$. The corrected intervals have coverage close to 0.95 for $\gamma\ge0.9$ and both run lengths. The table also shows the limit of the correction. With $\gamma=0.8$ and $T=200{,}000$ the lowest coverage is 0.84 for the corrected interval, 0.85 with the memory correction $\widetilde x_T$ and 0.79 for the second-pass update. Here $\lambda=0.2$, while $T^{-1/4}\approx0.05$, so this case is well outside the range described by Corollary~\ref{cor:corrected}.

\section{Discussion}
\label{sec:discussion}

Decayed error feedback moves the centre of the averaged estimator and leaves its spread unchanged. An interval that looks as precise as the uncompressed one can therefore be centred in the wrong place, and more data can make this worse. The gradients of the same run reveal the shift, and a correction based on their mean restores valid inference for every contractive compressor.

The practical advice is simple. If inference is the goal, use full error feedback when possible. If the memory is decayed, record the mean gradient and report the corrected interval, which costs nothing beyond the usual plug-in interval. The estimated shift in standard errors shows whether the correction matters.

Several limits remain. We assume that $\lambda$ tends to zero as $T$ grows. With a fixed $\lambda$ the iterates settle around a different point, and our correction in general removes only the part of the shift that is linear in $\lambda$. We consider one gradient per communication round, full participation and compression from the clients to the server only. Local steps, partial participation and compression in both directions would add further terms to the basic identity \eqref{eq:identity}. We also assume that every client trains the full model. Some federated methods save communication by giving weaker clients only a slice of the network \citep{diao2021,horvath2021}. In that setting, quantities measured from client updates can reflect the size of the slice more than the data, and some parameters may be trained by no client \citep{moayedikia2026capacity}. A correction built from client gradients would need a separate analysis there. The exact shift is proved for top-$k$ and fresh draws from a population. The dimension is fixed. Finally, the plug-in covariance needs a $d\times d$ matrix from each client. Random scaling \citep{lee2022} avoids this for the variance, but the correction itself needs an estimate of $H^{-1}\widehat g_T$, and it would be useful to obtain this product with less communication.

\bibliography{references}
\bibliographystyle{tmlr}

\appendix

\section{Moment bounds}
\label{app:moments}

Throughout the appendices $\F_{t-1}$ is the $\sigma$-field generated by the data before step $t$, and $y_t=\theta_t-\avg e_{t-1}$. From \eqref{eq:algorithm},
\begin{equation}
\label{eq:shifted}
y_{t+1}=y_t-\eta_t\avg g_t+\lambda\avg e_{t-1},\qquad \avg g_t=\frac1M\sum_jg^j(\theta_t,\xi_t^j).
\end{equation}
Indeed $\theta_{t+1}=\theta_t-\avg b_t+\avg e_t$, so $y_{t+1}=\theta_t-\avg b_t=\theta_t-\eta_t\avg g_t-(1-\lambda)\avg e_{t-1}$.

\begin{lemma}[Moments]
\label{lem:moments}
Let $\Cc$ be $\delta$-contractive, let Assumptions~\ref{ass:loss} and~\ref{ass:growth} hold, let $0<\alpha<1$ and $\lambda_T\to0$. There are $K$ and $T_1$ such that for all $T\ge T_1$, $t\le T+1$ and $j$,
\[
\E\norm{\theta_t}^2+\E\norm{y_t}^2\le K(\eta_t+\lambda^2),\qquad \E\norm{e_{t-1}^j}^2\le K\eta_t^2 .
\]
\end{lemma}

\begin{proof}[Proof under Assumption~\ref{ass:growth}\textup{(a)}]
Let $Q_t=\frac1M\sum_j\norm{e_{t-1}^j}^2$. By Assumption~\ref{ass:loss}(b), $\frac1M\sum_j\E[\norm{g_t^j}^2\mid\F_{t-1}]\le K(1+\norm{\theta_t}^2)$. Also $\norm{\avg e_{t-1}}^2\le Q_t$ and $\norm{\theta_t}^2\le2\norm{y_t}^2+2Q_t$. If $\delta=1$ then $e_t^j=0$ and only \eqref{eq:ybound} below is needed, so let $\delta<1$.

\emph{Memory.} Use \eqref{eq:contractive} and $\norm{p+q}^2\le(1+\beta)\norm q^2+(1+1/\beta)\norm p^2$ with $\beta=\delta/(2(1-\delta))$, for which $(1-\delta)(1+\beta)=1-\delta/2$. This gives
\begin{equation}
\label{eq:qbound}
\E[Q_{t+1}\mid\F_{t-1}]\le\Bigl(1-\frac\delta2\Bigr)Q_t+K\eta_t^2\bigl(1+\norm{y_t}^2+Q_t\bigr).
\end{equation}

\emph{Shifted iterate.} From \eqref{eq:shifted},
\[
\E[\norm{y_{t+1}}^2\mid\F_{t-1}]=\norm{y_t+\lambda\avg e_{t-1}}^2-2\eta_t\inner{y_t+\lambda\avg e_{t-1}}{\nabla F(\theta_t)}+\eta_t^2\,\E[\norm{\avg g_t}^2\mid\F_{t-1}].
\]
The first term is at most $(1+\frac{\mu\eta_t}2)\norm{y_t}^2+(1+\frac2{\mu\eta_t})\lambda^2Q_t$. For the second, $y_t+\lambda\avg e_{t-1}=\theta_t-\gamma\avg e_{t-1}$. By Assumption~\ref{ass:loss}(b) and Jensen's inequality, $\norm{\nabla F(\theta)}\le K\norm\theta$. Hence, for any $\epsilon>0$,
\[
\inner{\theta_t-\gamma\avg e_{t-1}}{\nabla F(\theta_t)}\ge\mu\norm{\theta_t}^2-K\norm{\avg e_{t-1}}\norm{\theta_t}\ge(1-\epsilon)\mu\norm{\theta_t}^2-K_\epsilon Q_t\ge(1-\epsilon)^2\mu\norm{y_t}^2-K_\epsilon Q_t .
\]
Choose $\epsilon$ with $(1-\epsilon)^2\ge3/4$. Then
\begin{equation}
\label{eq:ybound}
\E[\norm{y_{t+1}}^2\mid\F_{t-1}]\le(1-\mu\eta_t+K\eta_t^2)\norm{y_t}^2+K\Bigl(\eta_t+\frac{\lambda^2}{\eta_t}\Bigr)Q_t+K\eta_t^2 .
\end{equation}

\emph{Combination.} Let $B_t=B(1+\lambda^2/\eta_t)$ and $W_t=\norm{y_t}^2+B_tQ_t$, with $B$ so large that $K(\eta_t+\lambda^2/\eta_t)\le\frac\delta8B_t$ for all $t$. Since $\eta_t/\eta_{t+1}\to1$, there is $t_1$, free of $T$, with $B_{t+1}\le(1+\frac\delta8)B_t$ for $t\ge t_1$. In the bound for $\E[W_{t+1}\mid\F_{t-1}]$ obtained from \eqref{eq:qbound} and \eqref{eq:ybound}:
\begin{itemize}
\item the coefficient of $Q_t$ is at most $B_t\{\frac\delta8+(1+\frac\delta8)(1-\frac\delta2+K\eta_t^2)\}$, which for large $t$ is at most $B_t(1-\frac\delta8)\le B_t(1-\frac{\mu\eta_t}2)$;
\item the coefficient of $\norm{y_t}^2$ is at most $1-\mu\eta_t+K\eta_t^2+KB_{t+1}\eta_t^2$ with $B_{t+1}\eta_t^2\le K(\eta_t^2+\lambda^2\eta_t)$, so for large $t$ and small $\lambda$ it is at most $1-\frac{\mu\eta_t}2$;
\item the constant term is at most $K(\eta_t^2+\lambda^2\eta_t)$.
\end{itemize}
Therefore $\E W_{t+1}\le(1-\frac{\mu\eta_t}2)\E W_t+K(\eta_t^2+\lambda^2\eta_t)$ for $t\ge t_1$, after increasing $t_1$ if necessary. The first $t_1$ steps have coefficients that are bounded uniformly in $T$, so $\E W_{t_1}\le K$. As $\alpha<1$, iterating gives $\E W_t\le K(\eta_t+\lambda^2)$, which bounds $\E\norm{y_t}^2$. Now \eqref{eq:qbound} gives $\E Q_{t+1}\le(1-\frac\delta4)\E Q_t+K\eta_t^2$ for large $t$, hence $\E Q_{t+1}\le K\eta_t^2\le K\eta_{t+1}^2$. Finally $\E\norm{\theta_t}^2\le2\E\norm{y_t}^2+2\E Q_t$.
\end{proof}

\begin{proof}[Proof under Assumption~\ref{ass:growth}\textup{(b)}]
The gradients are bounded, so $\norm{e_t^j}\le\sqrt{1-\delta}\,(\norm{e_{t-1}^j}+K\eta_t)$ and hence $\norm{e_{t-1}^j}\le K\eta_t$ surely. This is the second bound. Also $\norm{y_{t+1}-y_t}\le K\eta_t$, so $\norm{y_t}\le Kt^{1-\alpha}$ surely.

\emph{Step 1: large values are very unlikely.} Let $\phi(y)=\sqrt{1+\norm y^2}$, $s_t=t^\varepsilon$ and $W_t=\exp\{s_t\phi(y_t)\}$, with $\varepsilon\in(0,\alpha)$ small. Suppose $\norm{y_t}\ge1/2$. Since $\theta_t=y_t+\avg e_{t-1}$ with $\norm{\avg e_{t-1}}\le K\eta_t$, Assumption~\ref{ass:growth}(b) gives, for $t$ large and $\lambda$ small,
\[
\E\Bigl[\frac{\inner{y_t}{y_{t+1}-y_t}}{\phi(y_t)}\Bigm|\F_{t-1}\Bigr]\le-c\,\eta_t ,\qquad c>0 .
\]
The Hessian of $\phi$ is bounded by one and $s_t\eta_t\to0$. Expanding the exponential gives
\[
\E\bigl[e^{s_t\phi(y_{t+1})}\bigm|\F_{t-1}\bigr]\le W_t\exp\{-cs_t\eta_t+Ks_t\eta_t^2+Ks_t^2\eta_t^2\}\le W_t\,e^{-cs_t\eta_t/2}
\]
for large $t$. Replacing $s_t$ by $s_{t+1}$ in the exponent multiplies the left side by at most $\exp\{(s_{t+1}-s_t)Kt^{1-\alpha}\}\le\exp\{K\varepsilon s_tt^{-\alpha}\}$, where $K$ does not depend on $\varepsilon$. This is at most $e^{cs_t\eta_t/4}$ when $\varepsilon$ is small. So $\E[W_{t+1}\mid\F_{t-1}]\le W_t$ on $\norm{y_t}\ge1/2$. On $\norm{y_t}<1/2$ and for $t$ large, $\phi(y_{t+1})\le1.13$ because $\sqrt{5/4}<1.13$, and hence $W_{t+1}\le e^{1.13s_{t+1}}$. Adding the two cases, $\E W_t\le Kte^{1.13s_t}$. Since $\phi(y)\ge\sqrt2>1.41$ for $\norm y\ge1$, Markov's inequality gives
\begin{equation}
\label{eq:tail}
\Pr(\norm{y_t}\ge1)\le Kt\,e^{-0.28\,t^\varepsilon}.
\end{equation}

\emph{Step 2: the mean square.} For $\norm\theta\le2$, Assumption~\ref{ass:growth}(b) gives $\inner\theta{\nabla F(\theta)}\ge\frac\mu2\norm\theta^2$. If $\norm{\theta_t}>2$ and $t$ is large, then $\norm{y_t}\ge1$, so by \eqref{eq:tail} and $\norm{\theta_t}\le Kt^{1-\alpha}$ we have $\E\norm{\theta_t}^2\ind\{\norm{\theta_t}>2\}\le K\eta_t^2$. The argument for \eqref{eq:ybound}, with $\mu/2$ in place of $\mu$ and $Q_t\le K\eta_t^2$, then gives
\[
\E\norm{y_{t+1}}^2\le(1-c\eta_t)\E\norm{y_t}^2+K(\eta_t^2+\lambda^2\eta_t).
\]
Iterating proves the first bound.
\end{proof}

\section{Proofs of the expansion and the corrected intervals}
\label{app:expansion}

\begin{proof}[Proof of Theorem~\ref{thm:expansion}]
All sums run over $T_0<t\le T$. Put $q(\theta)=\nabla F(\theta)-H\theta$. Divide \eqref{eq:shifted} by $\eta_t$ and average over the window:
\begin{equation}
\label{eq:identity}
\begin{aligned}
H(\avg x_T-x^*)={}&\underbrace{-\frac1n\sum\avg G_t}_{\mathrm I}\;\underbrace{-\frac1n\sum\{\avg g_t-\avg G_t-\nabla F(\theta_t)\}}_{\mathrm{II}}\;+\;\underbrace{\frac1n\sum\frac{y_t-y_{t+1}}{\eta_t}}_{\mathrm{III}}\\
&+\;\underbrace{\lambda\avg u_T}_{\mathrm{IV}}\;\underbrace{-\frac1n\sum q(\theta_t)}_{\mathrm V}.
\end{aligned}
\end{equation}
This is an exact identity. Multiply it by $\sqrt n$.

\emph{Term} I. The $\avg G_t$ are independent and identically distributed with mean zero and covariance $S$, so $\sqrt n\,\mathrm I\Rightarrow\N(0,S)$.

\emph{Term} II. The summands are martingale differences, since $\E\avg G=0$. By Assumption~\ref{ass:loss}(b) and Lemma~\ref{lem:moments}, $\E\norm{\sqrt n\,\mathrm{II}}^2\le\frac Kn\sum\E\norm{\theta_t}^2\le\frac Kn\sum(\eta_t+\lambda^2)\to0$.

\emph{Term} III. Summation by parts gives
\[
n\,\mathrm{III}=\frac{y_{T_0+1}}{\eta_{T_0+1}}-\frac{y_{T+1}}{\eta_T}+\sum_{t=T_0+2}^Ty_t\Bigl(\frac1{\eta_t}-\frac1{\eta_{t-1}}\Bigr),\qquad\Bigl|\frac1{\eta_t}-\frac1{\eta_{t-1}}\Bigr|\le Kt^{\alpha-1}.
\]
By Lemma~\ref{lem:moments}, $\E\norm{y_t}\le K(t^{-\alpha/2}+\lambda)$, so
\begin{equation}
\label{eq:three}
\E\norm{\sqrt n\,\mathrm{III}}\le\frac K{\sqrt n}\Bigl[1+T^\alpha(T^{-\alpha/2}+\lambda)+\sum_{t\le T}t^{\alpha-1}(t^{-\alpha/2}+\lambda)\Bigr]\le K\bigl(T^{(\alpha-1)/2}+\lambda T^{\alpha-1/2}\bigr).
\end{equation}
As $\lambda T^{\alpha-1/2}=\sqrt T\lambda\,T^{\alpha-1}$ and $\alpha<1$, this is $o(1+\sqrt T\lambda)$.

\emph{Term} IV. By Lemma~\ref{lem:moments}, $\E\norm{\avg u_T}\le\frac1n\sum\E\norm{\avg e_{t-1}}/\eta_t\le K$, so $\avg u_T=O_p(1)$.

\emph{Term} V. If $\nabla F$ is linear this term is zero. Otherwise Assumption~\ref{ass:loss}(a) and Lemma~\ref{lem:moments} give
\begin{equation}
\label{eq:five}
\E\norm{\sqrt n\,\mathrm V}\le\frac K{\sqrt n}\sum\E\norm{\theta_t}^2\le K\bigl(T^{1/2-\alpha}+\sqrt T\lambda^2\bigr).
\end{equation}
The first part tends to zero because $\alpha>1/2$, and the second is $o(\sqrt T\lambda)$ because $\lambda\to0$.

Multiply by $H^{-1}$ and put $Z_T=\sqrt n\,H^{-1}\mathrm I$. As $n\ge(1-\rho)T$, the factors $\sqrt n$ and $\sqrt T$ are interchangeable in the error terms. The last statement follows because $\sqrt n\,\lambda H^{-1}\avg u_T\to0$ in probability when $\sqrt T\lambda\to0$.
\end{proof}

\begin{proof}[Proof of Corollary~\ref{cor:corrected}]
Dividing \eqref{eq:shifted} by $\eta_t$ and averaging over the window gives the exact identity
\begin{equation}
\label{eq:gradidentity}
\widehat g_T=\lambda\avg u_T+\mathrm{III},
\end{equation}
with $\mathrm{III}$ as in \eqref{eq:identity}. This is the identity stated before the corollary, and \eqref{eq:three} bounds its last term. With \eqref{eq:identity},
\[
\widehat x_T-x^*=H^{-1}(\mathrm I+\mathrm{II}+\mathrm V)+\bigl(H^{-1}-\widehat H^{-1}\bigr)(\lambda\avg u_T+\mathrm{III}).
\]
Term II is negligible as before. By \eqref{eq:five}, $\sqrt n\,\mathrm V\to0$ when $\lambda=o(T^{-1/4})$. As $\widehat H\to H$ in probability and $H$ is positive definite, $\widehat H^{-1}=O_p(1)$ and $H^{-1}-\widehat H^{-1}=O_p(T^{-1/2}+T^{-\alpha/2}+\lambda)$.

The part with $\lambda\avg u_T$, multiplied by $\sqrt n$, is of order $\sqrt T\lambda(T^{-1/2}+T^{-\alpha/2}+\lambda)$ in probability. Here $\sqrt T\lambda\,T^{-\alpha/2}=T^{(1-\alpha)/2}\lambda\to0$ by the second condition, which follows from $\lambda=o(T^{-1/4})$ when $\alpha\ge1/2$, and $\sqrt T\lambda^2\to0$. By \eqref{eq:three}, the part with $\mathrm{III}$, multiplied by $\sqrt n$, is of order
\[
(T^{-1/2}+T^{-\alpha/2}+\lambda)\bigl(T^{(\alpha-1)/2}+\lambda T^{\alpha-1/2}\bigr)
\]
in probability. The products with $T^{(\alpha-1)/2}$ tend to zero because $\alpha<1$. The other three are $\lambda T^{\alpha-1}$, $\lambda T^{(\alpha-1)/2}$ and $\lambda^2T^{\alpha-1/2}\le\sqrt T\lambda^2$, and they also tend to zero.

If $\nabla F$ is linear then $\mathrm V=0$. With $\widehat H-H=O_p(T^{-1/2})$ the two parts are $O_p(\lambda)$ and $O_p(T^{\alpha/2-1}+\lambda T^{\alpha-1})$, so $\lambda\to0$ is enough.
\end{proof}

\begin{proof}[Proof of Proposition~\ref{prop:cov}]
Write $\widehat H-H=\frac1n\sum\{\avg h_t-\nabla^2F(\theta_t)\}+\frac1n\sum\{\nabla^2F(\theta_t)-H\}$, where $\avg h_t=\frac1M\sum_jh^j(\theta_t,\xi_t^j)$. The first sum is a martingale with second moment at most $K/n$. The second has expected norm at most $\frac Kn\sum\E\norm{\theta_t}\le K(T^{-\alpha/2}+\lambda)$. If $\nabla F$ is linear, $\nabla^2F(\theta)=H$ for all $\theta$, so the second sum is zero and $\widehat H-H=O_p(T^{-1/2})$. For $\widehat S$, fix $j$. By Assumption~\ref{ass:loss}(b) and Lemma~\ref{lem:moments}, $\frac1n\sum\E\norm{g_t^j-G_t^j}^2\to0$. By the Cauchy--Schwarz inequality the averages of $g_t^jg_t^{j\top}$ and $g_t^j$ then have the same limits in probability as those of $G_t^jG_t^{j\top}$ and $G_t^j$, and the law of large numbers applies to the latter. Clients are independent, so $S=M^{-2}\sum_j\Cov(G^j)$. The coverage statement follows from Corollary~\ref{cor:corrected} and Slutsky's lemma.
\end{proof}

\begin{proof}[Proof of Proposition~\ref{prop:memory}]
By \eqref{eq:gradidentity}, $\widetilde x_T-\widehat x_T=\widehat H^{-1}(\widehat g_T-\lambda\avg u_T)=\widehat H^{-1}\,\mathrm{III}$. Since $\widehat H^{-1}=O_p(1)$, (a) follows from \eqref{eq:three}. Part (b) follows from (a), Corollary~\ref{cor:corrected} and Slutsky's lemma.
\end{proof}

\section{Proof of the exact shift}
\label{app:shift}

\begin{lemma}[Law of large numbers for the memory]
\label{lem:lln}
Under the conditions of Theorem~\ref{thm:shift}, each frozen chain has a unique stationary law, with finite second moment, and $\avg u_T\to m$ in probability.
\end{lemma}

\begin{proof}
Fix a client and drop $j$. Let $u_t=e_t/\eta_t$ and $\rho_t=\gamma\eta_{t-1}/\eta_t$, so $\rho_t\to1$ as $t,T\to\infty$. Top-$k$ satisfies $\Rr(sv)=s\Rr(v)$ for $s>0$. Hence
\[
u_t=\Rr\bigl(g(\theta_t,\xi_t)+\rho_tu_{t-1}\bigr),\qquad\E\norm{u_t}^2\le K ,
\]
where the moment bound is Lemma~\ref{lem:moments}.

\emph{Step 1: two frozen chains merge at a geometric rate.} Run two frozen chains from $v$ and $v'$ with the same data, and look at them every $N$ steps. Write $(v_i,v_i')$ for the pair after $iN$ steps and $D_i=\norm{v_i}+\norm{v_i'}$. Since $\norm{\Rr(G+v)}\le\sqrt{1-\delta}(\norm v+\norm G)$, there is a constant $K_0$ with $\E[D_{i+1}\mid v_i,v_i']\le\kappa D_i+K_0$ and $\kappa=(1-\delta)^{1/2}<1$, for every $N\ge1$. Let $R=4K_0/(1-\kappa)$, take $N$ and $p$ from Assumption~\ref{ass:merge} with $\varrho=R$, and let $d_i=\ind\{v_i\ne v_i'\}(1+\epsilon D_i)$. Once the chains are equal they stay equal, so consider $v_i\ne v_i'$.
\begin{itemize}
\item If $D_i\le R$, then $\E[d_{i+1}\mid v_i,v_i']\le(1-p)+\epsilon(\kappa R+K_0)\le1-p/2\le(1-p/2)d_i$ for $\epsilon$ small.
\item If $D_i>R$, then $\E[d_{i+1}\mid v_i,v_i']\le1+\epsilon(\kappa D_i+K_0)$. This is at most $\vartheta(1+\epsilon D_i)$ if $1-\vartheta+\epsilon K_0\le\epsilon(\vartheta-\kappa)D_i$. For $\vartheta\ge(1+\kappa)/2$ the right side is at least $\epsilon\frac{1-\kappa}2R=2\epsilon K_0$, so it is enough that also $1-\vartheta\le\epsilon K_0$.
\end{itemize}
Hence $\E d_{i+1}\le\vartheta\E d_i$ for some $\vartheta<1$, and there is $\varrho_0<1$ with
\begin{equation}
\label{eq:merge}
\Pr(\text{the chains differ after }L\text{ steps})\le K\varrho_0^L(1+\norm v+\norm{v'}).
\end{equation}
This is a coupling form of the argument of \citet{hairer2011}.

\emph{Step 2: the stationary chain.} Extend $(\xi_t)$ to all integers $t$. For $s<t$ let $v_t^{(s)}$ be the frozen chain at time $t$ started from $0$ at time $s$. The chains $v^{(s)}$ and $v^{(s-1)}$ are at $0$ and $\Rr(G_s)$ at time $s$. By \eqref{eq:merge}, $\Pr(v_t^{(s)}\ne v_t^{(s-1)})\le K\varrho_0^{t-s}$, which is summable in $s$. By the Borel--Cantelli lemma $v_t^{(s)}$ is constant for all $s$ sufficiently far in the past, almost surely. Call the limit $\tilde u_t$. It satisfies $\tilde u_t=\Rr(G_t+\tilde u_{t-1})$ and is a fixed function of $(\xi_t,\xi_{t-1},\dots)$, so $(\tilde u_t)$ is stationary and ergodic. By \eqref{eq:contractive}, $\E\norm{v_t^{(s)}}^2$ is bounded uniformly in $s$ and $t$, so $\E\norm{\tilde u_t}^2<\infty$ by Fatou's lemma. The stationary law is unique. To see this, start one chain from any stationary law and another from $\tilde u_0$, drive them by the same later data, and apply \eqref{eq:merge} and dominated convergence. This backward construction is standard for iterated random functions \citep{diaconis1999}.

\emph{Step 3: comparison.} Fix $L$ and let $t>L$. Let $w$ be the frozen chain started at time $t-L$ from the \emph{actual} memory, $w_{t-L}=u_{t-L}$, and driven by the same data. By \eqref{eq:merge}, $\Pr(w_t\ne\tilde u_t)\le K\varrho_0^L$. Step 4 shows that for fixed $L$, $\norm{u_t-w_t}\to0$ in probability as $t,T\to\infty$. Letting $L\to\infty$ afterwards, $\norm{u_t-\tilde u_t}\to0$ in probability. Second moments are bounded, so $\E\norm{u_t-\tilde u_t}\to0$. Average over the window. A bounded number of early terms does not matter, and the ergodic theorem gives $\frac1n\sum\tilde u_{t-1}\to m_j$. As $e_{t-1}/\eta_t=(\eta_{t-1}/\eta_t)u_{t-1}$ with $\eta_{t-1}/\eta_t\to1$, the lemma follows after averaging over clients.

\emph{Step 4: the actual and frozen chains agree over a short window.} The two chains start from the same point and use the same data. They differ only through $\theta_\tau$ and $\rho_\tau-1$ for $t-L<\tau\le t$, and both tend to zero in probability. If the two chains keep the same coordinates at every step of the window, then $\norm{u_t-w_t}$ is at most
\[
K_L\sum_{\tau=t-L+1}^t\bigl\{\norm{g(\theta_\tau,\xi_\tau)-G_\tau}+\lvert\rho_\tau-1\rvert\norm{w_{\tau-1}}\bigr\}\to0\quad\text{in probability.}
\]
It remains to show that, with probability tending to one, they keep the same coordinates. Let $B$ be the vector that is compressed. Top-$k$ depends on $B$ only through the comparisons of $\lvert B_i\rvert$ with $\lvert B_l\rvert$, that is, through the signs of $B_i-B_l$ and $B_i+B_l$.

\emph{Under Assumption~\ref{ass:ties}\textup{(i)}.} For the frozen chain $B=G_\tau+w_{\tau-1}$ with $G_\tau$ independent of $w_{\tau-1}$. A law with no atoms satisfies $\sup_x\Pr(\lvert G_i\pm G_l-x\rvert\le\epsilon)\to0$ as $\epsilon\to0$. So with probability close to one all comparisons have a margin above $\epsilon$, whatever the past, and a perturbation smaller than $\epsilon/2$ does not change them. Induct over the $L$ steps.

\emph{Under Assumption~\ref{ass:ties}\textup{(ii)}.} Exact ties can now occur. Call the list of coordinates sent at each step of the window the history. There are finitely many histories. Follow one of them. In the frozen chain, $B_i\mp B_l$ at step $\tau'$ is then a linear form
\[
c_0+\sum_{\tau\le\tau'}c_\tau s_\tau,\qquad s_\tau=s(0,\xi_\tau),
\]
where the $c_\tau$ depend only on the covariates and the history, and $c_0$ only on the starting point and the history. In the actual chain the form is $\pi_0c_0+\sum_\tau\pi_\tau c_\tau s(\theta_\tau,\xi_\tau)$, where $\pi_\tau>0$ is the product of $\rho_{\tau+1},\dots,\rho_{\tau'}$, since both entries are multiplied by the same factors.
\begin{itemize}
\item If some $c_\tau\ne0$, then given the covariates the frozen form has no atom, uniformly in $c_0$. The probability that it lies within $\epsilon$ of zero tends to zero with $\epsilon$. Off this event a small perturbation does not change its sign.
\item If all $c_\tau=0$, the actual form equals $\pi_0c_0$, which has exactly the same sign as $c_0$. If $c_0=0$, both forms are exactly zero, and the tie rule decides both comparisons in the same way.
\end{itemize}
Take a union over the finitely many histories, steps and pairs $(i,l)$, and induct over the $L$ steps.

\emph{Under Assumption~\ref{ass:ties}\textup{(iii)}.} If $i$ is continuous, the comparison of $i$ and $l$ at step $\tau$ contains the fresh term $s_\tau(a_{\tau,i}\pm a_{\tau,l})$. Given $D$ and the past, this has no atom, and the argument for (i) applies. If $i$ and $l$ are both discrete, the coefficients $c_\tau$ depend only on the discrete covariates and the history, and the $s_\tau$ have no atom given $D$. The argument for (ii) applies with $D$ in place of $a$.
\end{proof}

\begin{proof}[Proof of Theorem~\ref{thm:shift} and Corollaries~\ref{cor:threshold} and~\ref{cor:symmetry}]
Theorem~\ref{thm:shift} follows from Theorem~\ref{thm:expansion} and Lemma~\ref{lem:lln}, since $\sqrt n\lambda H^{-1}(\avg u_T-m)=o_p(\sqrt n\lambda)$. Parts (i) and (ii) of Corollary~\ref{cor:threshold} are immediate. For (ii), the probability that a normal variable with unit variance and non-zero mean lies in a symmetric interval around zero is below its value at mean zero. In (iii) the centring error divided by the standard error is $\sqrt n\lambda\{(H^{-1}m)_i+o_p(1)\}/V_{ii}^{1/2}+O_p(1)$, which tends to infinity in absolute value. For Corollary~\ref{cor:symmetry}, top-$k$ is odd, because ties are decided by the index only. So $\Rr$ is odd. If $G$ and $-G$ have the same law, $-\tilde u_t$ is a stationary version of the same chain, and by uniqueness its law equals that of $\tilde u_t$. Hence $m_j=0$.
\end{proof}

\section{Verification for linear regression}
\label{app:linear}

Here $g(\theta,\xi)=s(\theta,\xi)a$ with $s(0,\xi)=-r$, where $r$ is the error at $x^*$. Suppose that given $a$ the error has a density that is positive on the whole line. Then Assumption~\ref{ass:ties}(ii) holds for every design.

\begin{lemma}[Merging in linear regression]
\label{lem:linear}
Assumption~\ref{ass:merge} holds in each of the following cases.
\begin{enumerate}[label=\textup{(\alph*)}]
\item For each coordinate $i$ the support of $a$ contains a point whose $k$ largest absolute entries are strictly larger than the others and include entry $i$.
\item The design has an intercept and binary covariates only, and the patterns ``all covariates 0'' and ``only covariate $l$ equal to 1'' have positive probability for each $l$.
\item $k=1$, and the design has an intercept, binary covariates and continuous covariates. The patterns in \textup{(b)} have positive probability together with continuous covariates arbitrarily near $0$. With all binary covariates equal to 0, each continuous covariate can exceed 1 in absolute value while the other continuous covariates are arbitrarily near 0.
\end{enumerate}
\end{lemma}

Designs that mix binary and continuous covariates with $k\ge2$ are covered by Lemma~\ref{lem:allk}.

\begin{proof}
In all cases we give a finite sequence of draws, each from an open set or from a pattern of positive probability, after which the two chains are equal for all starting points in the ball $\{\norm v\le\varrho\}$. Its probability is bounded below. In the proof, $s$ denotes the multiplier of a draw.

\emph{Case} (a). Take the points $a^1,a^2,\dots$ for $i=1,2,\dots$ one after another, with $\lvert s\rvert$ in an interval so far out that the $k$ large entries of $sa^i$ dominate everything stored so far. Both chains then send the same $k$ coordinates, which become 0 in both. Coordinates that are not sent keep their difference, and coordinates that are equal in the two chains stay equal, because they receive the same increments and are sent at the same times. After every coordinate has been sent once, the chains are equal.

\emph{Case} (b), $k=1$. Treat the binary covariates one at a time. Let $p$ and $p'$ be the stored values of covariate $l$ in the two chains. Write $[s]$ for a draw with only covariate $l$ equal to 1, and $[s]_0$ for a draw with only the intercept. Every multiplier used is far larger than the starting ball, so the other binary covariates are never sent and keep their values.
\begin{itemize}
\item $[s]_0$ with $\lvert s\rvert$ large sends the intercept, so its memory is 0 in both chains.
\item Take $[q]$ with $q>\varrho$ and then $[s]_0$ with $s\gg q$. If $p>0$, covariate $l$ was sent and is 0. If $p<0$, the intercept was sent and covariate $l$ holds $q+p\in(0,q)$. If $p=0$, the tie rule leaves $0$ or $q$. So in each chain covariate $l$ is now 0 or lies in $(0,q+\varrho)$, and the intercept memory is 0.
\item If ties go to the covariate, another draw $[q]$ sends covariate $l$ in both chains. It is then 0 in both, and $[s]_0$ resets the intercept.
\item If ties go to the intercept, take $[-q']$ with $q'>q+\varrho$. The entry for $l$ is $p-q'$ with $p\in[0,q+\varrho)$, so its absolute value is at most $q'$. The intercept is sent, and covariate $l$ becomes strictly negative in both chains. Then $[-q'']$ sends covariate $l$ in both chains, because $\lvert p-q''\rvert>q''$ for $p<0$, and $[s]_0$ with $\lvert s\rvert$ large resets the intercept.
\end{itemize}
Covariate $l$ is now 0 in both chains. It receives no increment while the other covariates are treated and so stays 0. After all covariates have been treated, a last $[s]_0$ makes the chains equal.

\emph{Case} (b), $k\ge2$. A draw $[s]$ with $\lvert s\rvert$ large sends both the intercept and covariate $l$, and possibly other entries, which also become 0. Entries that are 0 in both chains receive no increment while other covariates are treated. After one such draw for each $l$, every entry is 0 in both chains.

\emph{Case} (c). First treat the binary covariates as in case (b), with the continuous covariates so close to 0 that they do not affect any strict comparison. The exact ties used above are between the intercept and a binary covariate and are not affected by the continuous covariates. Then set all binary covariates to 0 and use the argument of case (a) for the intercept and the continuous covariates. The binary entries stay 0 in both chains.
\end{proof}

\section{Verification for logistic regression}
\label{app:logistic}

Now $s(0,\xi)=\sigma(a^\top x^*)-Y$, or $\omega\{\sigma(a^\top x^*)-Y\}$ with the random multiplier.

\begin{lemma}[No accidental ties in logistic regression]
\label{lem:logisticties}
\textup{(a)} If the covariates other than the intercept have a joint density, Assumption~\ref{ass:ties}\textup{(i)} holds. \textup{(b)} If, given the discrete covariates $D$, the continuous covariates have a joint density and at least one of them has a non-zero coefficient in $x^*$, Assumption~\ref{ass:ties}\textup{(iii)} holds. \textup{(c)} With the random multiplier, Assumption~\ref{ass:ties}\textup{(ii)} holds for every design.
\end{lemma}

\begin{proof}
(a) For $i\ne l$ and each value of $Y$, $G_i\pm G_l=(\sigma(a^\top x^*)-Y)(a_i\pm a_l)$ is a real-analytic function of the covariates. It is not constant, since it vanishes where $a_i\pm a_l=0$ and not elsewhere. The level sets of a non-constant real-analytic function have measure zero, so there is no atom. (b) Given $D$ and $Y$, $\sigma(a^\top x^*)-Y$ is a non-constant analytic function of the continuous covariates. So is its product with $a_i\pm a_l$ when $i$ is continuous, for the reason given in (a). (c) Given $a$ and $Y$, $\sigma(a^\top x^*)-Y\ne0$ and $\omega$ has a density.
\end{proof}

\begin{lemma}[Merging in logistic regression, top-1]
\label{lem:logistic1}
Let the design have an intercept. Suppose that the pattern ``all binary covariates 0'' with continuous covariates arbitrarily near $0$ has positive probability, and so does ``only binary covariate $l$ equal to 1'' for each $l$. Suppose also that, with all binary covariates 0, each continuous covariate can take values near $\zeta$ and near $-\zeta$ for some $\zeta>2$ while the others are arbitrarily near $0$. If there are binary covariates, let the random multiplier be used. Then Assumption~\ref{ass:merge} holds for $k=1$.
\end{lemma}

\begin{proof}
\emph{Adaptive choice of draws.} We describe a strategy that looks at the current pair of states and chooses the kind of the next draw from a finite list. A kind fixes the pattern of the binary covariates, the value of $Y$, a small neighbourhood for the continuous covariates and, if used, a subinterval for $\omega$. Each kind has probability at least $p_0>0$ given the past. If the strategy makes the chains equal within $N$ steps for every start in the ball and every draw of the chosen kinds, the chains merge within $N$ steps with probability at least $p_0^N$. ``Near 0'' means within a small $\nu$, chosen at the end of the proof.

Replacing $(x^*,Y)$ by $(-x^*,1-Y)$ changes the sign of $G$, and top-1 is odd, so we may assume that $\sigma_0=\sigma(x_1^*)\le1/2$, where $x_1^*$ is the intercept. Call a draw \emph{idle} if all covariates other than the intercept are 0 or near 0. Its multiplier is about $\sigma_0$ if $Y=0$ and about $-(1-\sigma_0)$ if $Y=1$, up to the factor $\omega$, which we take in $[1-\kappa,1]$ for idle draws.

\emph{Idle steps.} Consider repeated idle draws of one sign. In each chain a step sends either the intercept or another entry. An entry that has been sent is then 0 or near 0. It can be sent again only when the intercept entry is also near 0. This happens at most once, because the intercept entry moves in one direction by steps of a fixed size until it is sent, and after that it equals the current multiplier. So the number of steps that do not send the intercept is bounded, by some $N_0$, in each chain. Among $4N_0+2$ consecutive steps there are therefore two consecutive steps at which \emph{both} chains send the intercept. Stop after the second. At that step the intercept entry was equal to one idle multiplier, and it was the largest entry. Hence in both chains the intercept memory is 0, and every other entry is at most one idle multiplier in size.

\emph{Continuous covariate $l$.} Take idle steps with $Y=0$ as above. All other entries are then at most $1/2$ in size, up to a small error. Next draw covariate $l$ near $\pm\zeta$, the others near 0, $Y=1$ and $\omega\ge1$ if used, with the sign chosen so that $\sigma(a^\top x^*)\le1/2$. The multiplier satisfies $\lvert s\rvert\ge1/2$, up to a small error. The entry for $l$ is at least $\lvert s\rvert\zeta-1/2$ in size. This exceeds $\lvert s\rvert$, the size of the intercept entry, because $\lvert s\rvert(\zeta-1)>1/2$. It also exceeds $1/2$. Both chains therefore send $l$, which becomes 0 in both, and the intercept memory is $s<0$ in both. Then take idle steps with $Y=1$, which push the intercept further in the same direction, until both chains send it at two consecutive steps. In these steps, and in all later steps, the largest entry is bounded away from 0. So covariate $l$, which is near 0 and equal in the two chains, is not sent and stays equal. Repeat for the next continuous covariate.

\emph{Binary covariate $l$.} Start with idle steps, of the same sign as the last draw if there was one, until both chains send the intercept, so that its memory is 0 in both. Let $\sigma$ and $\tau=1-\sigma$ be the sizes of the two multipliers, before $\omega$, when only binary covariate $l$ equals 1. Let $p$ be the stored value of $l$ when the intercept memory is 0. A draw with multiplier $s$ then compares $\lvert s\rvert$ with $\lvert p+s\rvert$. It sends $l$, and sets $p$ to 0, if $ps>0$ or $\lvert p\rvert>2\lvert s\rvert$. If $ps<0$ and $\lvert p\rvert<2\lvert s\rvert$, it sends the intercept and changes $p$ to $p+s$. If $p=0$ the tie rule decides. If $ps<0$ and $\lvert p\rvert=2\lvert s\rvert$, the tie rule decides, and either outcome is allowed below. Between draws, unless stated otherwise, take idle steps of the same sign as $s$ until both chains send the intercept, which resets it to 0 in both. These steps may also send $l$ and set $p$ to 0. Suppose $\sigma\le\tau$. Otherwise exchange the two signs throughout.
\begin{itemize}
\item Repeat draws with $s>0$. After boundedly many draws $p\ge0$ in both chains, and this remains true.
\item If ties go to the binary covariate, one more draw with $s>0$ sets $p=0$ in both chains.
\item If ties go to the intercept and both values are positive, one more draw with $s>0$ sets both to 0. If both are 0 there is nothing to do. If one is 0 and the other positive, draw once with $s=\sigma\omega_1$, $\omega_1<1$. The value 0 becomes $\sigma\omega_1$ and the positive value becomes 0. After the idle steps, either both are 0 and we are done, or the values are $\sigma\omega_1$ and 0. In that case draw with $s=-\tau\omega_2$, $\omega_2>1$. Since $\sigma\omega_1<\tau\omega_2$, the intercept is sent in both chains, so its memory is again 0 in both, and both values of $p$ become negative. Now draw once more with $s<0$ \emph{immediately}, with no idle steps in between. This sends $l$ in both chains. (Idle steps at this point could send $l$ in one chain only.) Idle steps with a negative multiplier then reset the intercept.
\end{itemize}
Now $l$ is 0 in both chains and the intercept memories agree. If an entry other than the intercept and $l$ is sent in either chain during this sequence, restart the sequence at once, beginning with idle steps of the same sign as the last draw. All intercept entries here are bounded away from 0, so an entry that has been sent, and is 0 or near 0, is not sent again. Each chain has at most $d-2$ such entries, so there are at most $2(d-2)$ restarts. Entries treated earlier are equal in the two chains and are 0 or near 0, so they are never sent and stay equal.

When every covariate has been treated, idle steps lead to a common step at which the intercept is sent, after which the two chains are equal.

\emph{Choice of $\nu$.} The numbers of idle steps, draws and restarts above are bounded in terms of $d$, $\varrho$, $\kappa$, $\zeta$ and the sizes of the finitely many multipliers. This gives a bound $N$ on the total number of steps that is the same for all small $\nu$, as long as entries that are 0 or near 0 are not sent when the intercept entry is bounded away from 0. Since $\lvert s\rvert\le1+\kappa$, the covariates near 0 add at most $N(1+\kappa)\nu$ to any entry over $N$ steps. Two kinds of comparison need a margin, and both margins are uniform over the starting points. The first keeps entries that are 0 or near 0 from being sent, and its margin is the lower bound on the intercept entry. The second consists of the strict inequalities between multipliers, such as $\lvert s\rvert(\zeta-1)>1/2$ and $\sigma\omega_1<\tau\omega_2$. Choose $\nu$ so small that $N(1+\kappa)\nu$ and the effect of the near-zero covariates on the multipliers are below these margins. The comparison of $\lvert p+s\rvert$ with $\lvert s\rvert$ has no uniform margin, because $p$ can be arbitrarily close to 0, and it needs none. Both entries contain the same $s$, and the near-zero covariates do not change $p$, so the outcome follows exactly from $p$ and $s$. By induction over the steps, all comparisons are decided as described, and the bound $N$ holds.
\end{proof}

\section{Merging for top-$k$ with $k\ge2$}
\label{app:allk}

Sending two or more entries makes merging easier. When a draw has only the intercept, at least one other stored entry is also sent, so old memory is flushed out.

\begin{lemma}[Merging for $k\ge2$]
\label{lem:allk}
Let $g(\theta,\xi)=s(\theta,\xi)a$ and $2\le k<d$. Let the design have an intercept, $q\ge0$ continuous covariates and $d-1-q$ binary covariates. Suppose that for some $c>0$ and $0<s_1<s_2$:
\begin{enumerate}[label=\textup{(\alph*)}]
\item the pattern ``all binary covariates 0'' has positive probability and, if $q\ge k-1$, so does ``only binary covariate $l$ equal to 1'' for each $l$;
\item given each of these patterns, the continuous covariates have a density that is positive on $[-2c,2c]^q$;
\item for each of these patterns $d_0$ and almost every $a_c\in[-2c,2c]^q$, $\Pr\{s(0,\xi)\in[s_1,s_2]\mid D=d_0,A_c=a_c\}>0$, where $D$ is the vector of binary covariates and $A_c$ the vector of continuous covariates.
\end{enumerate}
Then Assumption~\ref{ass:merge} holds.
\end{lemma}

Condition (c) holds for linear regression when the error has a density that is positive on the whole line. It holds for logistic regression, with or without the random multiplier, because $\sigma(a^\top x^*)$ is bounded away from 0 and 1 on a bounded set and $Y=0$ has positive probability given the covariates.

\begin{proof}
All draws below have $s\in[s_1,s_2]$. Fix the ball $\{\norm v\le\varrho\}$ and a small $\nu>0$, chosen last. The same draws are used for every pair of starting points. $K$ depends only on $d$, $c$ and $s_2$.

\emph{Step 1: flush.} Take $d$ draws with all binary covariates 0 and all continuous covariates at most $\nu$ in size. Over these draws the increments of any entry other than the intercept add up to at most $K\nu$ in size. We claim that afterwards every entry other than the intercept is at most $3K\nu$. Suppose that entry $i$ is larger than $3K\nu$ at the end. Then it was never sent, since an entry that has been sent is at most $K\nu$ from then on, and it was larger than $2K\nu$ at every step. At each step $k\ge2$ entries are sent, so at least one entry other than the intercept is sent, and the largest such entry is among them. That entry is at least as large as entry $i$, so it exceeds $2K\nu$, and therefore it had not been sent before. So each of the $d$ draws sends for the first time an entry other than the intercept and $i$. There are only $d-2$ of these, a contradiction. Now take one more draw of the same kind. Either the intercept is sent and becomes 0, or it is not sent and is then no larger than some other entry. After the flush, all entries of both chains are at most $K'\nu$ in size.

\emph{Step 2, when $q\ge k-1$.} Use draws with exactly $k$ sizeable covariates: the intercept, which equals 1, and $k-1$ others, where a chosen continuous covariate lies near $c$ and a chosen binary covariate equals 1. All other continuous covariates are at most $\nu$ in size and all other binary covariates are 0.
\begin{itemize}
\item For each binary covariate $l$, choose the intercept, $l$ and $k-2$ continuous covariates.
\item For each continuous covariate $i$, choose the intercept, $i$ and $k-2$ other continuous covariates.
\end{itemize}
In each draw the $k$ chosen entries are at least $\frac12s_1\min(c,1)-K''\nu$ in size and all other entries are at most $K''\nu$. For $\nu$ small, \emph{both} chains send exactly the chosen entries. An entry is 0 in both chains after it has been chosen. From then on it receives the same increments in both chains and is sent at the same times, so it stays equal. After all these draws every entry has been chosen, and the chains are equal.

\emph{Step 2, when $q\le k-2$.} Repeat draws with all binary covariates 0 and all $q$ continuous covariates near $c$. The intercept and the continuous entries are at least $\frac12s_1\min(c,1)-K''\nu$ in size, and there are $q+1\le k-1$ of them. The stored binary entries are at most $K'\nu$ and receive no increment. So each step sends the intercept, all continuous entries and at least one binary entry, and the binary entries sent are the largest ones. While some binary entry is non-zero, at least one non-zero binary entry is sent and is 0 from then on. After as many steps as there are binary covariates, every entry is exactly 0 in both chains.

The number of draws is fixed, and the same finite list of draws serves all starting points in the ball. Each draw in the list has positive probability. This follows from (a) and from integrating the conditional probability in (c) against the density in (b) over the chosen neighbourhood. The product of these probabilities is the required $p$.
\end{proof}

\begin{proof}[Proof of Theorem~\ref{thm:models}]
(a) Assumption~\ref{ass:ties}(ii) holds as noted at the start of Appendix~\ref{app:linear}. Assumption~\ref{ass:merge} is Lemma~\ref{lem:linear} or Lemma~\ref{lem:allk}. (b) Assumption~\ref{ass:ties} is Lemma~\ref{lem:logisticties}(a), (b) or, with the multiplier, (c). Assumption~\ref{ass:merge} is Lemma~\ref{lem:logistic1} for $k=1$ and Lemma~\ref{lem:allk} for $k\ge2$. (c) Use Lemma~\ref{lem:logisticties}(c) with the same two lemmas.
\end{proof}

\section{Numerical check of merging}
\label{app:mergecheck}

We ran 2,000 pairs of frozen chains from different starting points, driven by the same data, for top-$k$ with $k\in\{2,3,5\}$ and six designs with ten coefficients (nine for the RAND data). Table~\ref{tab:merge} reports the share of pairs that are exactly equal after a given number of steps. All pairs were equal after 1,000 steps. For the RAND data, where Lemma~\ref{lem:allk} does not apply because rows are resampled, merging was only slightly slower.

\begin{table}[H]
\centering\small
\caption{Share of 2,000 pairs of frozen chains that are exactly equal after 30, 100 and 300 steps. Every design also has an intercept.}
\label{tab:merge}
\vskip 6pt
\begin{tabular}{lccccccc}
\toprule
Model & Binary & Continuous & Multiplier & $k$ & 30 steps & 100 steps & 300 steps \\ \midrule
Linear & 4 & 5 & no & 2 & 0.465 & 0.980 & 1.000 \\
Linear & 4 & 5 & no & 3 & 0.918 & 1.000 & 1.000 \\
Linear & 4 & 5 & no & 5 & 1.000 & 1.000 & 1.000 \\
Logistic & 0 & 9 & no & 2 & 0.357 & 0.950 & 1.000 \\
Logistic & 0 & 9 & no & 3 & 0.885 & 1.000 & 1.000 \\
Logistic & 0 & 9 & no & 5 & 1.000 & 1.000 & 1.000 \\
Logistic & 4 & 5 & no & 2 & 0.386 & 0.956 & 1.000 \\
Logistic & 4 & 5 & no & 3 & 0.899 & 1.000 & 1.000 \\
Logistic & 4 & 5 & no & 5 & 1.000 & 1.000 & 1.000 \\
Logistic & 9 & 0 & yes & 2 & 0.469 & 0.965 & 1.000 \\
Logistic & 9 & 0 & yes & 3 & 0.978 & 1.000 & 1.000 \\
Logistic & 9 & 0 & yes & 5 & 1.000 & 1.000 & 1.000 \\
Logistic & 7 & 2 & yes & 2 & 0.423 & 0.958 & 1.000 \\
Logistic & 7 & 2 & yes & 3 & 0.935 & 1.000 & 1.000 \\
Logistic & 7 & 2 & yes & 5 & 1.000 & 1.000 & 1.000 \\
RAND data & 4 & 4 & yes & 2 & 0.394 & 0.901 & 0.999 \\
RAND data & 4 & 4 & yes & 3 & 0.865 & 0.999 & 1.000 \\
RAND data & 4 & 4 & yes & 5 & 0.997 & 1.000 & 1.000 \\
\bottomrule
\end{tabular}
\end{table}

\end{document}